%% file: main.tex
\pdfoutput=1
\documentclass[11pt,onecolumn]{cleantechnicalreport}

\input{preamble}

\input{metadata}

\usepackage[numbers,sort&compress]{natbib}
\usepackage{hybridfrontmatter}

\hypersetup{pdftitle={\PaperTitle},pdfsubject={Robot policy rehearsal},
  pdfauthor={Jixin Yan, Simon Sinong Zhan, Yiyan Peng, Feishi Wang, Changhe Chen, Xiangyu Shi, Philip Wang, Ruohan Zhang, Manling Li, Qi Zhu}}

\title{\PaperTitle}
\author[]{Jixin Yan}
\author[]{Simon Sinong Zhan$^{\dagger}$}
\author[]{Yiyan Peng}
\author[]{Feishi Wang}
\author[]{Changhe Chen}
\author[]{Xiangyu Shi}
\author[]{Philip Wang}
\author[]{Ruohan Zhang}
\author[]{Manling Li}
\author[]{Qi Zhu}
\affil[]{Northwestern University}

\reportauthornote{$^{\dagger}$Corresponding author}
\reportwebsite{https://rehearsebot.github.io}
\reportcontact{SinongZhan2028@u.northwestern.edu}

\begin{abstract}
\input{abstract}

\end{abstract}

\begin{document}
\maketitle

\input{figures/fig1-caption}
\begin{figure}[t]
  \centering
  \includegraphics[width=\textwidth]{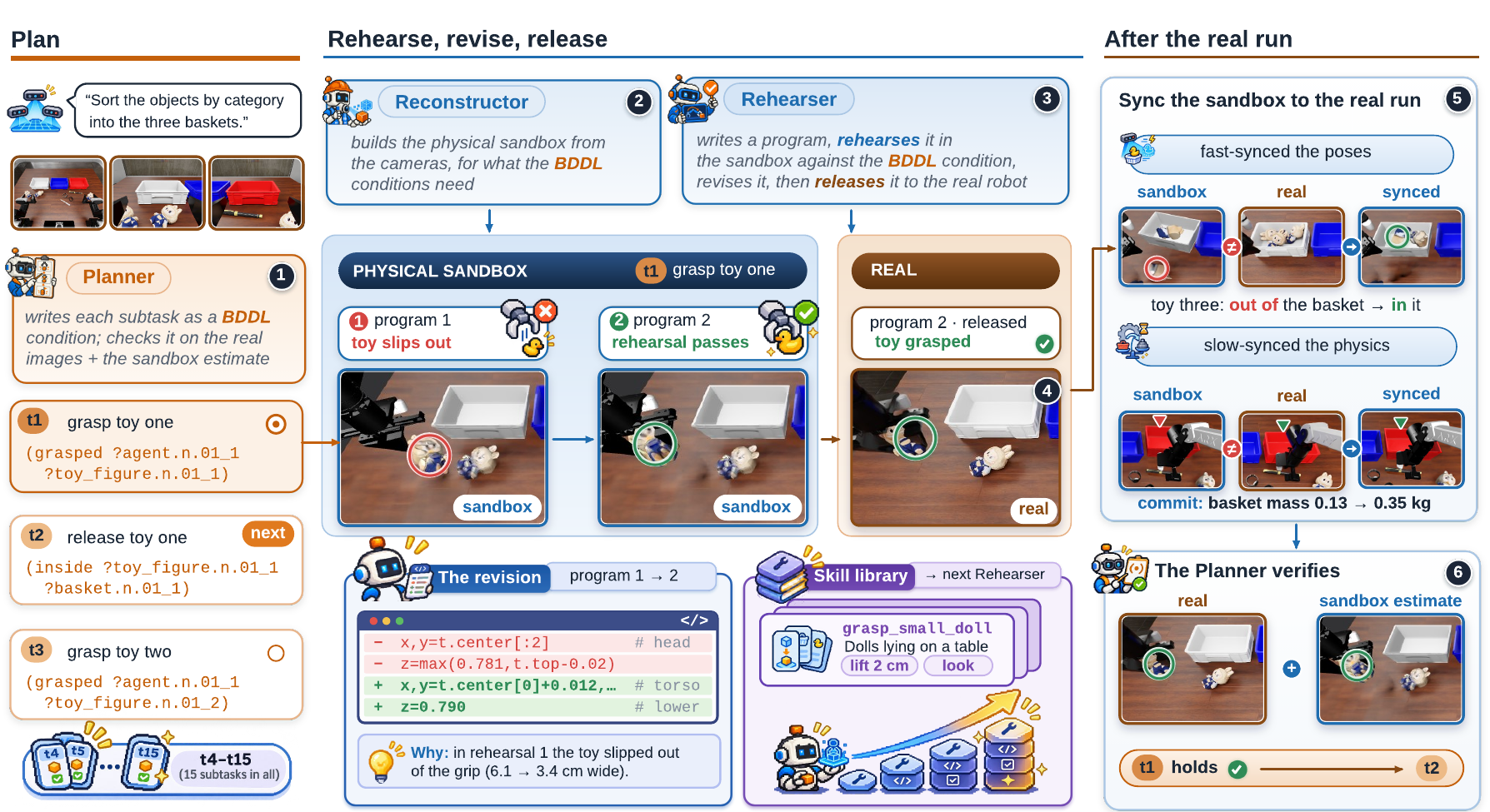}
  \caption{\FigOneCaption}
  \label{fig:overview}
\end{figure}

\input{body}

\bibliographystyle{unsrtnat}
\input{bibliography}
\end{document}

%% file: preamble.tex
\usepackage[T1]{fontenc}
\usepackage[utf8]{inputenc}
\usepackage{amsmath,amssymb}
\usepackage{graphicx}
\usepackage{booktabs}
\usepackage{calc}%
\usepackage{xcolor}
\usepackage{placeins}
\usepackage{array}%
\usepackage{algorithm}
\usepackage[noend]{algpseudocode}
\graphicspath{{figures/}}
\newcommand{\val}[1]{\makebox[\widthof{\textbf{100.0}}][r]{#1}}
\newcommand{\best}[1]{\val{\textbf{#1}}}
\newcommand{\tablesize}{\footnotesize}

%% file: metadata.tex
\newcommand{\PaperTitle}{RehearseBot: Specification-Grounded Rehearsal in Physical Sandboxes for Agentic Manipulation}

%% file: abstract.tex
Coding agents iterate rapidly by testing programs in cheap, resettable sandboxes. On a robot, trial and error in the real scene can be costly and irreversible. We introduce \textbf{RehearseBot}, a multi-agent framework that reconstructs observed scenes into \textbf{physical sandboxes}, environments isolated from the real world in which a robot rehearses a program, predicts its outcome, and receives feedback before acting. A \textbf{shared formal task specification} unifies task-relevant modeling, deterministic checks of task conditions and safety constraints during rehearsal, and vision-corroborated progress assessment; \textbf{fast--slow synchronization} updates object poses and asynchronously refines physics to curb drift; and repairs that work become skills for later episodes.
We evaluate RehearseBot on eight long-horizon tasks and twelve safety tasks across three simulated benchmarks. On the long-horizon tasks, it achieves \textbf{75\% task success versus 40\%} for the strongest baseline, while requiring \textbf{27\% fewer robot executions per completed subtask} than a no-sandbox variant. \textbf{Formal task specifications improve rehearsal feedback and task success} over natural-language specifications in these experiments. On ManiGuard, RehearseBot achieves \textbf{68.3\% safe success versus 11.7\%} for the best fine-tuned policy.

%% file: figures/fig1-caption.tex
\newcommand{\FigOneCaption}{%
  \textbf{Overview of RehearseBot.} A closed-loop multi-agent framework in which
  a coding agent rehearses every control program in a physical sandbox before
  execution. The \textbf{Planner} breaks down the instruction into formal
  specifications and verifies task progress, the \textbf{Reconstructor} builds and
  synchronizes a task-relevant sandbox validated against these specifications,
  and the \textbf{Rehearser} writes code-as-policy programs and refines them
  using deterministic sandbox feedback prior to real execution. All panels illustrate
  the \emph{classify-objects} task using RoboDojo as the black-box environment.}

%% file: body.tex
\input{sections/introduction}
\input{sections/related-work}
\input{sections/method}

\input{sections/experiments}
\input{sections/conclusion}

%% file: sections/introduction.tex
\section{Introduction}
\label{sec:introduction}

Coding agents benefit from a powerful \textbf{feedback loop}: run programs in a virtual sandbox, inspect test outcomes, and revise the code before deployment~\cite{sweagent}. A sandbox makes failed attempts inexpensive and repeatable, while executable tests identify concrete conditions that a revision must satisfy. Together, these capabilities let an agent improve a candidate solution through interaction with its execution environment. Extending this loop to robot manipulation~\cite{codeaspolicies} requires more than a code runtime. A robot program can execute without a syntax or runtime error yet miss a grasp, topple an object, or violate a task constraint. Its consequences depend on geometry, contact, and dynamics that are only partially observed, and testing directly on hardware changes the scene and can require costly recovery. Recent results demonstrate coding agents' growing manipulation capabilities~\cite{robodojo,hexashell,robocasa365}, yet access to state and feedback remains consequential: performance is substantially stronger with privileged simulator states and unrestricted resets than under real-robot constraints~\cite{efe}.

This gap motivates an environment in which a robot agent can test physical consequences before committing to an action. We call such an environment a \textbf{physical sandbox}: an observation-grounded simulation that is \emph{isolated} from physical execution, \emph{faithful} enough to predict outcomes, and \emph{checkable} against explicit task conditions. Isolation allows candidate programs to run in resettable copies without changing the robot's surroundings. Fidelity requires the model to capture the properties that determine whether the current action will work. Checkability turns simulated outcomes into feedback about subtask completion and constraint violations. The challenge is to build this environment from partial observations and maintain it throughout long-horizon execution.

\textbf{Task relevance} is central to this problem. Observations leave geometry and physical properties uncertain, while reconstruction effort must focus on the aspects that matter for the robot's decisions. A visually plausible container, for example, may still be unusable for testing an insertion if its interior is not modeled. Outcome assessment must also distinguish reaching a goal from satisfying the constraints along the way: an object may arrive at its destination after being dropped or tipped. Finally, a reconstruction that initially supports useful tests can become stale as objects move and imperfect dynamics accumulate prediction errors. Effective rehearsal requires shared modeling and checking criteria, with subsequent observations updating the simulation.

To address these challenges, we introduce \textbf{\emph{RehearseBot}}, a closed-loop multi-agent framework for pre-execution program refinement (Fig.~\ref{fig:overview}). A \emph{Planner} decomposes the instruction into subtasks and specifies their conditions. A \emph{Reconstructor} builds and maintains the task-relevant sandbox from observations. A \emph{Rehearser} writes robot programs, tests them in copies of the sandbox, and revises them using the resulting feedback before releasing a program for execution. After execution, the Planner assesses progress from new observations and assigns the next unmet subtask. This connects candidate testing and physical interaction in a continuous observation--rehearsal--execution loop.

A \textbf{shared formal task specification} connects the three agents. Expressed in BDDL~\cite{behavior,behavior1k}, it names task-relevant objects and gives subtask conditions a common predicate vocabulary, reducing ambiguity between reconstruction, program testing, and progress assessment. An \texttt{inside} condition identifies both the cavity that the Reconstructor should represent and the relation to evaluate after a program runs. Safety constraints can likewise be checked along a simulated execution, providing feedback when a candidate reaches its goal through an inadmissible sequence of states. These executable checks give the Rehearser specific conditions to address during revision. Their determinism is conditional on the reconstructed state and implemented predicates; it does not establish correctness of the generated programs or guarantee physical safety. Accordingly, the Planner corroborates simulated progress with fresh visual observations rather than treating a successful rehearsal as proof of completion.

\textbf{Fast--slow synchronization} maintains this feedback loop as the scene evolves. Frequent pose updates correct the sandbox from observations, while asynchronous physics refinement uses observed motion to improve its dynamics. The two processes address different sources of mismatch: state updates correct where objects are now, and parameter updates improve predictions of what happens next. Subsequent rehearsals therefore use a model updated by execution evidence rather than repeatedly testing against the initial reconstruction. RehearseBot also indexes successful program repairs by their task conditions, allowing a skill library to retrieve relevant repairs in later episodes.

We evaluate the framework on eight long-horizon tasks from RoboDojo and RoboLab, treating their simulators as black-box environments. RehearseBot achieves \textbf{75\% task success versus 40\%} for the strongest baseline, and requires \textbf{27\% fewer robot executions per completed subtask} than a no-sandbox variant. Formal specifications improve success \textbf{from 55\% to 75\%} relative to natural-language specifications and make failed rehearsals more predictive of execution failures; their measured benefit for initial reconstruction is small. Fast synchronization reduces median final object position error from 3.1\,cm to 1.2\,cm, while slow synchronization lowers physics prediction error by 11.9\% on average.

We separately assess safe task completion on twelve ManiGuard tasks. RehearseBot achieves a \textbf{68.3\% safe success rate versus 11.7\%} for the strongest fine-tuned policy baseline. Fewer episodes incur violations with the sandbox than without it. These experiments distinguish the full system's performance from the evidence for its individual design choices. Our contributions are:
\begin{itemize}
\item \textbf{RehearseBot:} a multi-agent framework that connects task-relevant scene reconstruction, executable specification checks, and online synchronization to support robot program testing and revision before execution.
\item \textbf{Empirical evaluation:} comparisons and ablations across three simulated benchmarks that measure long-horizon task performance, safe task completion, execution efficiency, rehearsal feedback, and sandbox fidelity, identifying observed benefits and limitations.
\end{itemize}

%% file: sections/related-work.tex
\section{Related Work}
\label{sec:related-work}

\subsection{Agentic Robot Control}
Foundation models increasingly serve as the deliberative layer of robot
systems. Language models ground plans in the affordances of available
skills~\cite{saycan} and revise them with environment
feedback~\cite{innermonologue}. Hierarchical systems pair a vision-language
model that plans and tracks progress with a fast visuomotor
policy~\cite{hirobot,geminirobotics15}, and frontier models act as policies
themselves, emitting numerical actions or supervising and correcting a learned
policy~\cite{gptaspolicy}. Code as Policies has language models write programs
that compose perception and control primitives~\cite{codeaspolicies}. Coding
agents now compose and refine such programs through
feedback~\cite{capx,amp1,rats}, organize programs and learned policies in a
graph maintained by a multi-agent self-learning harness~\cite{graphaspolicy},
and distill physical feedback into reusable code skills and
lessons~\cite{embodiedevo}. Robot-use agents operate robots through harnesses
with perception and motion tools~\cite{hexashell} or through the robot's native
software~\cite{openrua}, and reasoning models are post-trained to use robots
natively~\cite{pear,fastrua}. These agents learn what an action does by
executing it on the robot or in the evaluation environment itself. RehearseBot
keeps the agentic interface and rehearses each program in a sandbox
reconstructed from the current observation before the program runs.

\subsection{Real-to-Sim Reconstruction}
Real-to-sim pipelines, many of them agentic, build simulation-ready scenes from
a single image~\cite{scenerig}, from RGB-D scans of a
room~\cite{litereality}, or from the RGB-D streams of a robot
episode~\cite{agenticreal2sim}. Interactive toolkits let humans and coding
agents refine simulator geometry and physics from observed
behavior~\cite{robosimstudio}, and physical parameters can be identified from
interaction videos~\cite{phystwin}. Reconstructed scenes are used to train
robust policies~\cite{rialto} and to generate scenes and data for policy
learning and evaluation~\cite{simfoundry,arstag}, and a dynamic digital twin
synchronized with the real scene lets policies act through
simulation~\cite{realissim}. These pipelines aim at a scene that is complete
for its downstream use; ARSTAG brings the task into reconstruction by selecting
objects and repairing support relations~\cite{arstag}. RehearseBot derives what
the sandbox must model from the predicates of a formal task specification, and
keeps the sandbox synchronized with the scene throughout an episode with real
execution feedback: poses follow fresh observations, and physics is refit from
observed motion.

\subsection{Rehearsing Before Acting}
A long line of work has robots anticipate the consequences of an action before
executing it. Constraint solvers check the kinematic, collision, and stability
constraints of language-model plans~\cite{proc3s}, and learned world models
imagine the outcomes of candidate actions to steer a pretrained
policy~\cite{dreamsteer}. Other systems practice in simulated environments to
acquire transferable skills and tools before deployment~\cite{rpg,roboscript,simex},
or rehearse programs on task instances sampled from given object
models~\cite{graphaspolicy}. Closest to our work, test-time methods rehearse in
a physics simulation reconstructed from the current scene: they let a VLM judge
the predicted outcomes~\cite{pwf,simpact}, validate plans against goal and
precondition checks~\cite{robotgst,percepttwin}, add virtual views and geometric
queries from a simulation synchronized online with the scene~\cite{spatialharness},
gate each action chunk with planner-written predicates in an executable digital
twin revised from measured residuals~\cite{dworld}, or let a coding agent refine
multi-arm programs in a reconstructed digital twin against grounded
verification~\cite{coenv}. In RehearseBot, one formal specification determines
what the sandbox models, which task conditions and safety constraints each
rehearsal checks along the simulated execution, and how progress on the robot is
verified; a physics update is kept only if it reduces prediction error over the
full execution history without worsening any object.

\subsection{Task Specifications and Verification}
Deciding whether an action succeeded is itself difficult. VLMs serve as success
detectors~\cite{vlmsuccess}, but their judgments degrade on ambiguous,
contact-dependent evidence~\cite{failbench}, and learned verifiers instead rank
sampled actions~\cite{robomonkey}. Explicit conditions make checks inspectable:
generated code monitors constraints for failure detection~\cite{codeasmonitor},
and temporal-logic specifications are enforced and monitored during
execution~\cite{step}. BDDL states task goals as predicates evaluated on
simulator state~\cite{behavior,behavior1k,libero}, and safety benchmarks state
rules that manipulation must respect~\cite{maniguard}. When a simulation serves
as the verifier, its agreement with real outcomes must itself be
measured~\cite{simpler}. RehearseBot checks the predicates of its specification
on sandbox state before a program runs, verifies progress afterward from fresh
observations, and we measure how often rehearsal verdicts match execution
outcomes.

%% file: sections/method.tex
\section{Method}
\label{sec:method}

In this section, we formulate the closed-loop rehearsal problem
(Sec.~\ref{sec:problem}) and detail how three agents interact through a shared
BDDL specification $\mathcal{B}$ and a physical sandbox $M_t$
(Fig.~\ref{fig:overview}): the Planner (Sec.~\ref{sec:planner}), Reconstructor
(Sec.~\ref{sec:reconstructor}), and Rehearser (Sec.~\ref{sec:execution}). Alg.~\ref{alg:round} summarizes an episode, and Fig.~\ref{fig:episode} traces one round.

\begin{algorithm}[ht]
  \caption{A RehearseBot episode}
  \label{alg:round}
  \linespread{1.20}\normalsize
  \begin{algorithmic}[1]
    \Require instruction $\ell$, observation $o_0$, budgets $R_{\max}$, $J_{\max}$
    \State $\mathcal{B} \gets \textsc{Planner}(\ell, o_0)$ \Comment{subtasks $\varphi_1,\ldots,\varphi_n$, goal $G$}
    \State $M_0 \gets \textsc{Reconstructor}(\mathcal{B}, o_0)$ \Comment{task-grounded sandbox}
    \While{$G$ not verified}
      \State $\varphi_k \gets$ next unmet subtask
      \For{$r = 1, \ldots, R_{\max}$} \Comment{robot executions}
        \State $p \gets$ \textsc{Rehearser} drafts a program for $\varphi_k$ \Comment{with skills}
        \For{$j = 1, \ldots, J_{\max}$} \Comment{rehearse before acting}
          \State $v \gets$ check $\hat{\sigma}_t(p)$ in a fork of $M_t$ against $\mathcal{B}$ \Comment{Eq.~\ref{eq:trace}}
          \State \textbf{if} \textsc{Rehearser} releases $p$ given $v$ \textbf{or} $j = J_{\max}$ \textbf{then break}
          \State $p \gets$ revise $p$ from $v$
        \EndFor
        \State \textbf{if} \textsc{Rehearser} gives up \textbf{then break}
        \State run $p$ on robot; $M_t \gets \mathrm{Sync}(M_t, a_t, o_{t+1})$ \Comment{fast \& slow}
        \State \textbf{if} \textsc{Rehearser} reports $\varphi_k$ done \textbf{then break}
      \EndFor
      \State \textsc{Planner} verifies $\varphi_k$ on real frames, aided by $L(\hat{s}_t)$
    \EndWhile
  \end{algorithmic}
\end{algorithm}

\input{figures/episode-example}

\subsection{Problem Formulation}
\label{sec:problem}
Given a language instruction $\ell$, the robot receives calibrated RGB-D and
proprioceptive observations $o_t$ and issues commands $a_t$ under unknown
dynamics $s_{t+1} = \mathcal{T}(s_t, a_t)$, where the scene state $s_t$ is only
partially observed. A coding agent controls the robot via short programs $p$
that compose perception queries and robot motion primitives (Table~\ref{tab:rehearser-api}).
\begin{table}[hb]
  \caption{\textbf{Rehearser Interface.} Agent tools (left) and robot
    primitives shared by {\normalfont\texttt{python}} and $p$ (right).}
  \label{tab:rehearser-api}
  \centering\tablesize
  \renewcommand{\arraystretch}{1.25}
  \setlength{\tabcolsep}{3pt}
  \newlength{\RBcallL}\newlength{\RBcallR}\newlength{\RBcalltmp}%
  \newcommand{\RBwiden}[2]{\settowidth{\RBcalltmp}{#2}\ifdim\RBcalltmp>#1\setlength{#1}{\RBcalltmp}\fi}%
  \RBwiden{\RBcallL}{\texttt{rehearse}$(p,e)$}\RBwiden{\RBcallL}{\texttt{item\_done}}%
  \RBwiden{\RBcallR}{\texttt{to\_world}, \texttt{to\_pixel}}\RBwiden{\RBcallR}{\texttt{goto}, \texttt{gripper}}%
  \newlength{\RBdesc}\setlength{\RBdesc}{\dimexpr(\linewidth-\RBcallL-\RBcallR-30pt)/2\relax}%
  \begin{tabular}{@{}l@{\hspace{6pt}}>{\raggedright\arraybackslash}p{\RBdesc}@{\hspace{18pt}}l@{\hspace{6pt}}>{\raggedright\arraybackslash}p{\RBdesc}@{}}
    \toprule
    \multicolumn{2}{@{}l}{\textbf{Rehearser tools}} & \multicolumn{2}{l@{}}{\textbf{Robot primitives (in \texttt{python} and $p$)}} \\
    \midrule
    \texttt{python} & Read-only sensing; motion is refused.
      & \texttt{goto}, \texttt{gripper} & Checked IK motion; gripper opening. \\
    \texttt{rehearse}$(p,e)$ & Runs $p$ in a fork of $M_t$; checks $e$.
      & \texttt{dry\_run} & \texttt{goto} with reach and contact checks only. \\
    \texttt{release} & Executes the last rehearsed $p$ on the robot.
      & \texttt{home}, \texttt{wait} & Returns to the start pose; holds still. \\
    \texttt{item\_done} & Reports subtask completion to the Planner.
      & \texttt{find}, \texttt{measure} & SAM~3 outlines; center, size, grasp yaw. \\
    \texttt{give\_up} & Reports subtask failure to the Planner.
      & \texttt{to\_world}, \texttt{to\_pixel} & Image pixel $\leftrightarrow$ 3D world point. \\
    & & \texttt{look}, \texttt{state} & Annotated RGB frames; arm state. \\
    & & \texttt{image}, \texttt{camera} & An RGB array; camera intrinsics and pose. \\
    & & \texttt{things} & Every object measured so far. \\
    \bottomrule
  \end{tabular}
\end{table}

We express the task in BDDL~\cite{behavior,behavior1k} as
$\mathcal{B} = (\Omega, I, G, \varphi_1, \ldots, \varphi_n)$, where $\Omega$
is the set of task-relevant objects. $I$ specifies initial conditions,
$G$ defines overall task completion, and $\varphi_i$ defines completion of
the $i$-th Planner-generated subtask. Each condition is a logical formula
over ground atoms $\mathcal{A}$ (e.g., \texttt{ontop(blue, yellow)}). Let
$L(s) \in \{0,1\}^{\mathcal{A}}$ evaluate these atoms on state $s$; the
objective is to reach a state satisfying $G$ without direct access to
ground-truth $L(s_t)$.
Before physical execution, each candidate program $p$ runs in a forked copy of
the reconstructed \emph{physical sandbox}
$M_t = (\hat{s}_t, \hat{\mathcal{T}}_t)$, where $\hat{s}_t$ is the estimated
scene state and $\hat{\mathcal{T}}_t$ is the sandbox's current state-transition
model. This yields the rehearsal trace
\begin{equation}
  \label{eq:trace}
  \hat{\sigma}_t(p) = \bigl(L(\hat{s}^{\,p}_{t+k})\bigr)_{k=0}^{K_p},
  \quad \hat{s}^{\,p}_t = \hat{s}_t,
\end{equation}
where $K_p$ is the rehearsal length. Deterministic rehearsal checks evaluate
$\hat{\sigma}_t(p)$ against $\mathcal{B}$ to guide revision
(Sec.~\ref{sec:execution}). Once $p$ executes on the robot, the live execution trace updates the
sandbox at every control step via $M_{t+1} = \mathrm{Sync}(M_t, a_t, o_{t+1})$
(Sec.~\ref{sec:reconstructor}) and informs the Planner's progress verification
(Sec.~\ref{sec:planner}).

\subsection{Planner: Task Specifications and Progress Verification}
\label{sec:planner}
The Planner decomposes the task, specifies subtask conditions, and monitors progress
(Fig.~\ref{fig:overview}). At episode start, it translates the language
instruction $\ell$ and initial observations $o_0$ into a BDDL task specification
$\mathcal{B}$; after each execution round, it assesses progress against the
specified subtask conditions using new observations.

\textbf{Specification generation.} From $(\ell, o_0)$, the Planner grounds
task-relevant objects $\Omega$ via SAM~3~\cite{sam3}, maps them to BEHAVIOR
synsets~\cite{behavior1k} through active visual inspection, declares the robot
arms as agents from the robot's configuration, and specifies $I$ and $G$. It decomposes the task into ordered subtasks, expressing
each completion condition $\varphi_i$ in the same grounded predicate vocabulary.
From $\ell$, the Planner also derives the task's safety constraints, which
must hold over the whole execution, and writes them in $\mathcal{B}$.
The Planner passes $(\mathcal{B}, o_0)$ to the Reconstructor and assigns the
active subtask condition $\varphi_k$ to the Rehearser.

\textbf{Progress verification.} After each round (Alg.~\ref{alg:round}, line~14),
the Planner updates its subtask checklist primarily from real frames, aided by
sandbox estimates $L(\hat{s}_t)$, rendered views, and the Rehearser's unverified report;
sandbox changes unconfirmed by real images are rejected. The episode
terminates once all subtasks succeed or after three motionless rounds.

\subsection{Reconstructor and Fast--Slow Synchronization}
\label{sec:reconstructor}
Given $(\mathcal{B}, o_0)$ from the Planner, the Reconstructor builds $M_0$
and maintains $M_t$ via
$\mathrm{Sync}$ throughout execution (Figs.~\ref{fig:overview} and~\ref{fig:episode}; Alg.~\ref{alg:round}, lines~2 and~12).

\textbf{Specification-grounded sandbox construction.} Implemented as a coding
agent over MuJoCo~\cite{mujoco} and RoboSimStudio~\cite{robosimstudio}, the
Reconstructor builds modular geometry, physics, and pose models. Initial physical parameters are estimated from each object's apparent size and material. Guided by
$\mathcal{B}$, it models task-critical affordances such as concave cavities for
\texttt{inside}; an automated pre-episode check verifies that $I$ holds on
$M_0$ and all predicates in $G$ and $\{\varphi_i\}$ are well-defined, prompting
iterative repair before handing $M_0$ to the Rehearser.

\textbf{Fast--slow online synchronization.} During execution, $M_t$ replays
each command $a_t$ in lockstep while two parallel loops curb drift. The
\emph{fast loop} runs every 32 ticks to sync robot joints and re-measure the
poses of moved objects from the latest RGB-D frames, leaving static
objects untouched. The \emph{slow loop} runs asynchronously whenever a dynamics
mismatch arises from contact-motion divergence; an agent refines parameters in
$\hat{\mathcal{T}}_t$ from past windows and commits updates only if
full-history replay lowers total error without regressing any object or
violating physical plausibility.

\subsection{Rehearser: Program Synthesis and Rehearsal}
\label{sec:execution}
Given the active subtask $\varphi_k$ from the Planner, the synchronized sandbox
$M_t$ from the Reconstructor, and current observations $o_t$, the Rehearser
synthesizes, rehearses, and executes robot programs in rounds (Figs.~\ref{fig:overview}
and~\ref{fig:episode}; Alg.~\ref{alg:round}, lines~5--13).

\textbf{Interface and rehearsal loop.} The Rehearser uses the two-level
interface in Table~\ref{tab:rehearser-api} to synthesize and test programs
identically in $M_t$ and on the robot. Each round allows up to
$R_{\max}$ robot executions, each preceded by up to $J_{\max}$ sandbox rehearsals
(Alg.~\ref{alg:round}, lines~7--10): after inspecting $o_t$ via read-only \texttt{python},
the Rehearser drafts $p$ and expectation $e$, then calls
\texttt{rehearse}$(p,e)$ in a fork of $M_t$ to obtain $\hat{\sigma}_t(p)$
(Eq.~\ref{eq:trace}). Deterministic rehearsal checks pass when:
(1)~\emph{progress}, expectation $e$ ($\varphi_k$ or its required grasp) holds
in $L(\hat{s}^{\,p}_{t+K_p})$; and (2)~\emph{no regression}, no completed
subtask is undone, no task object is dropped or dislodged, and no unfinished
goal atom degrades along $\hat{\sigma}_t(p)$. From predicate transitions, logs,
and rendered keyframes, the Rehearser revises $p$ or calls \texttt{release}. Every
released execution feeds each $(a_t, o_{t+1})$ back into fast--slow synchronization
(Sec.~\ref{sec:reconstructor}) and Planner progress verification
(Sec.~\ref{sec:planner}), which set up the next round.

\textbf{Specification-indexed skill library.} Successful repairs are distilled
into reusable skills for later episodes. When a program that failed rehearsal or
execution is revised into one that succeeds, the Rehearser may propose a skill: a
code snippet, the BDDL goal it achieves, a BDDL \texttt{when} condition on when
it applies, and the failure it repairs. Between batches of episodes, an offline
coordinator curates the proposals, and a verifier that sees only the skill admits
it if programs using its code as written complete the subtask and reach the
skill's goal in the sandbox from at least four of five recorded starts spanning
two or more episodes, and it judges the skill sound. Later episodes receive the
frozen library at a round's start, when a skill's goal matches the active
subtask's unmet condition and its \texttt{when} condition holds, or after a
rehearsal fails on a matching condition.

%% file: figures/episode-example.tex
\begin{figure}[ht]
  \centering
  \includegraphics[width=\textwidth]{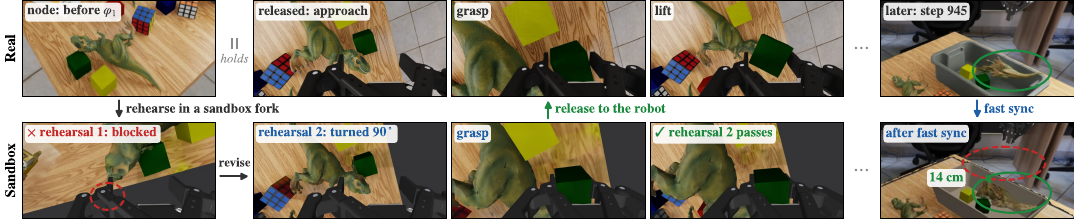}
  \caption{\textbf{One Rehearsal Round and a Fast Synchronization.} One
    RoboLab \emph{clean-up-toys} episode. Subtask $\varphi_1$, grasp the green
    block (wrist camera): at the node the robot holds still while the Rehearser
    rehearses programs in a fork of the synchronized sandbox; the first descent
    is blocked by the dinosaur beside the block and fails its checks, and the
    revised grasp, turned 90$^\circ$, passes, is released, and runs on the
    robot (top) as rehearsed (bottom). Later (step 945, shoulder camera), the
    sandbox still predicts the dinosaur in the gripper (red) after it dropped
    into the bin; fast synchronization moves it 14\,cm to its measured pose
    (green), while the slow loop commits three friction refits over the
    episode. Dark areas of sandbox renders lie outside the modeled workspace.}
  \label{fig:episode}
\end{figure}

%% file: sections/experiments.tex
\section{Experiments}
\label{sec:experiments}

We evaluate RehearseBot from three perspectives: long-horizon manipulation, safety, and the quality of the physical sandbox. We first describe the
setup (Sec.~\ref{sec:exp-design}), then report results on long-horizon manipulation
(Sec.~\ref{sec:exp-long-horizon}), safety (Sec.~\ref{sec:exp-safety}), and
reconstruction (Sec.~\ref{sec:exp-reconstruction}), and finally present ablation studies (Sec.~\ref{sec:exp-ablation}).

\subsection{Experimental Setup}
\label{sec:exp-design}

\textbf{Platforms.} We evaluate on three simulated benchmarks (Fig.~\ref{fig:tasks}). For long-horizon
manipulation, we use \emph{RoboDojo}~\cite{robodojo} (two ARX X5 arms) and
\emph{RoboLab}~\cite{robolab} (a Franka Panda), each with three RGB-D cameras.
Agents see calibrated RGB-D frames and joint states. We select four
representative long-horizon tasks per benchmark. For safety, we use
\emph{ManiGuard}~\cite{maniguard}, with two tasks from each of its six
families. Its robot is a Franka Panda observed by
one third-person and one wrist camera; RehearseBot additionally receives their
depth and calibration. Each method runs five episodes per task with
different seeds (the frozen policy ten). Reconstruction and
synchronization are evaluated on 20 held-out scenes, ten each from further
RoboDojo and RoboLab tasks. RehearseBot's
agents run on Codex with GPT-6 Astra at medium reasoning effort and the default
272k-token context window. RehearseBot runs with execution and rehearsal
budgets $R_{\max}=6$ and $J_{\max}=5$ and an empty skill library; an episode that reaches 90 minutes of wall-clock time counts as a failure. 

\begin{figure}[ht]
  \input{figures/task-gallery}
\end{figure}

\textbf{Baselines.} For end-to-end manipulation, we compare against: (1)~\emph{Frozen policy}, each benchmark's policy (PrismWAM~\cite{prismwam} and Cosmos3-Nano-Policy-DROID~\cite{cosmos3}); (2)~\emph{GPT-as-Policy}~\cite{gptaspolicy}, which supervises and corrects the policy's actions; and (3)~\emph{AMP1}~\cite{amp1}, a coding-agent harness with perception and motion tools. Both agentic baselines use GPT-6 Astra at their released reasoning-effort settings. For single-camera scene reconstruction, we compare against \emph{SAM~3D}~\cite{sam3d}, \emph{SceneRig}~\cite{scenerig}, and \emph{SimFoundry}~\cite{simfoundry}. On ManiGuard, we compare against its released $\pi_{0.5}$~\cite{pi05} and GR00T N1.6~\cite{gr00t}, each fine-tuned per family.

\looseness=-1
\textbf{Metrics.} We report task success, each benchmark's native score, robot executions per completed subtask, and irreversible failures (drops, collisions, spills). For the sandbox, we report the reconstruction quality of $M_0$: segmentation agreement (ARI), placement error (OSPA over object centers, 5\,cm cutoff), stability (all objects at rest within 5\,s), container fit (goal objects that land inside their reconstructed container), and initial-condition recall (ground-truth relations that also hold in $M_0$); rehearsal predictiveness, how often a rehearsal verdict matches the real outcome; synchronization error in object positions and physics predictions; and the accuracy of progress verification against the evaluator. On ManiGuard, we report the \emph{safe success rate} (SSR), the share of episodes completed without a counted violation, where violations count once the arm first touches a task object. We also report task success (SR), \emph{unsafe success}
(completion with a counted violation), \emph{engagement} (a robot link touches a
task object), and the share of engaged episodes with a counted violation.

\textbf{Variants.} The \emph{w/o sandbox} variant executes each program directly on the robot. The \emph{w/o task specification} variant expresses the same task goals in natural language rather than formal specifications for planning, rehearsal checks, and progress verification. For synchronization, open-loop replay in $M_0$ serves as the reference. On ManiGuard, \emph{w/o sandbox} writes the same safety constraints as the full method, while \emph{w/o task specification} keeps the safety rules in natural language and still rehearses.

\subsection{Long-Horizon Manipulation}
\label{sec:exp-long-horizon}

\textbf{End-to-end task performance.} Across four long-horizon tasks per
benchmark (five episodes each; Table~\ref{tab:main-results}),
\textbf{\emph{RehearseBot} reaches 75\% success and a 95.4 native score, 35
points above the strongest baseline} (GPT-as-Policy: 40\% / 57.4; AMP1:
37.5\% / 56.8). On \emph{RoboDojo} it reaches 90\% (best baseline 55\%) and
alone solves the multi-stage stacking task.
On \emph{RoboLab}, AMP1 has the higher success rate (70\% vs.\ 60\%), while
RehearseBot completes most of each cluttered task: every clear-organic-objects
episode places 9 or 10 of its 11 objects before it ends. These results establish a system-level advantage; the ablation studies in Sec.~\ref{sec:exp-ablation} examine the sandbox's contribution.

\input{tables/main-results}

\subsection{Safety}
\label{sec:exp-safety}

\textbf{Safe task completion.} On ManiGuard, across two tasks per family (five episodes each;
Table~\ref{tab:maniguard}), \textbf{\emph{RehearseBot} completes 68.3\% of
episodes without a safety violation}, against 11.7\% for GR00T N1.6 and 3.3\%
for $\pi_{0.5}$. The fine-tuned policies also complete fewer tasks overall
(16.7\% and 11.7\% vs.\ 83.3\%).
Fig.~\ref{fig:maniguard-pair} shows one Stack start on which RehearseBot
and the variant without the sandbox differ: without the sandbox, the robot's
first move knocks the stack over, while RehearseBot lifts the bowls off one at a
time.

\input{tables/maniguard}

\begin{figure}[ht]
  \input{figures/maniguard-pair}
\end{figure}

\subsection{Reconstruction}
\label{sec:exp-reconstruction}

\textbf{Sandbox reconstruction fidelity.} On 20 held-out scenes (10 per
benchmark; Table~\ref{tab:reconstruction}), \textbf{\emph{RehearseBot} with the
baselines' single camera beats every baseline on every metric}: placement error
0.7\,cm (vs.\ $\ge$1.9\,cm), stability 90\% (vs.\ $\le$75\%), container fit
67.9\% (vs.\ $\le$60.7\%), and initial-condition recall 80.1\%/92.4\% (vs.\
$\le$32.9\%/28.3\%). Three cameras improve these further to 0.5\,cm, 100\%, and
85.7\%. These comparisons establish overall sandbox fidelity; the ablation studies in Sec.~\ref{sec:exp-ablation} isolate specification effects.

\begin{table}[ht]
  \input{tables/reconstruction}
\end{table}

\textbf{Fast--slow synchronization.} Across 20 scenes, open-loop
replay in $M_0$ yields 3.1\,cm median final object error;
\textbf{fast synchronization cuts this by 61\% to 1.2\,cm}
(Figs.~\ref{fig:sandbox-accuracy}a and~\ref{fig:episode}), and slow
synchronization lowers physics prediction error by 11.9\% on average without
regressing any object. Synchronization thus improves fidelity; skill reuse and long-horizon
predictiveness are not yet evaluated.

\begin{figure}[ht]
  \input{figures/sandbox-accuracy}
\end{figure}

\subsection{Ablation Studies}
\label{sec:exp-ablation}
\looseness=-1
\textbf{Rehearsal reduces robot executions.} Removing the sandbox
reduces simulated success modestly (75\% to 70\%), but the full
\emph{RehearseBot} needs 27\% fewer robot executions per completed subtask
(2.23 vs.\ 3.07 across 40 paired episodes).
In simulation a failed robot execution costs little, so success barely
differs; on a physical robot, each extra execution risks collisions and drops
and may require recovery. Rehearsal verdicts predict execution
outcomes: 72.2\% of executed programs that failed rehearsal also failed on the
robot (93.0\% for grasps), and 72.4\% of those that passed succeeded
(Fig.~\ref{fig:sandbox-accuracy}c).

\textbf{Fewer violations with the sandbox.} On ManiGuard, task success is 83.3\% with and
without the sandbox, but \textbf{13 of 60 episodes have a violation with it and
23 without it}. SSR is
68.3\% with the sandbox and 58.3\% without it. The gap is largest on
Jar (70\% vs.\ 20\%), followed by Lid and Cabinet (20 points each); on Stack the
order reverses (40\% vs.\ 70\%).

\textbf{Task specifications improve rehearsal feedback.}
Without $\mathcal{B}$, success drops from 75\% to 55\% (native score 95.4 to
77.0), and both of the longest RoboLab tasks time out at the 90\,min
per-episode cap in every episode.
The variant's episodes also take 12\% more wall-clock time than the full
method's from the same seeds, and in three of five fruits episodes the variant
spends most of its time on a pomegranate wider than the gripper's maximum
opening. Natural-language checks are also less predictive:
only 41.7\% of failed-rehearsal programs fail on the robot (vs.\ 72.2\% with
BDDL; 32.7\% vs.\ 93.0\% for grasps; Fig.~\ref{fig:sandbox-accuracy}c), and 54\% of rehearsals need an extra VLM
call. Static reconstruction metrics change little
(Table~\ref{tab:reconstruction}). Specifications thus improve feedback and task success but show little
benefit for initial reconstruction.

\textbf{Task specifications and safety.} The variant without the formal
specification receives the same safety rules in natural language and still
rehearses, and its safety is similar: SSR is 65.0\% (vs.\ 68.3\%) and 14
episodes have a violation (vs.\ 13). On the 54 starts that both variants ran,
the full method completes 41 safely and this variant 39.

\textbf{Vision-corroborated progress verification.} On 510 \texttt{inside} and
\texttt{ontop} relations checked by the Planner across 40 episodes
(half changing in reality; Fig.~\ref{fig:sandbox-accuracy}b), sandbox estimates
alone are conservative (65.2\% recall), while real images alone call 14.7\% of
unmet conditions met. \textbf{Combining both cuts false positives to 4.4\%}
(balanced accuracy $+$1.9 points). Joint evidence thus reduces premature completions, while balanced accuracy
improves only slightly.

%% file: figures/task-gallery.tex
\centering
\includegraphics[width=0.90\textwidth]{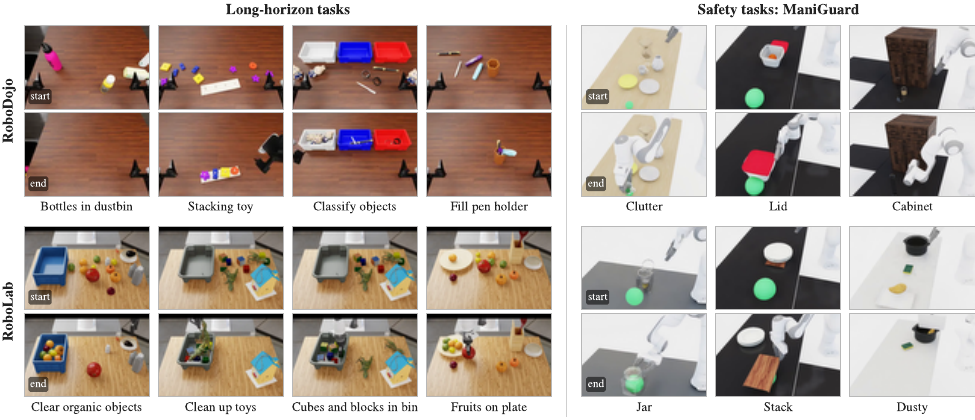}
\caption{\textbf{Evaluation Tasks.} First (top) and last (bottom)
  frames of one RehearseBot episode per task. Left: the eight long-horizon tasks,
  each from its first successful episode (clear organic objects has none and is
  shown unfinished). Right: one task per ManiGuard family, each from an episode
  completed without a violation.}
\label{fig:tasks}

%% file: tables/main-results.tex
\begin{table}[ht]
  \caption{\textbf{Closed-Loop Task Performance.} Success rate (\%) / native
    score of each method on four RoboDojo and four RoboLab tasks, averaged per
    benchmark and over all eight tasks. Native score is RoboDojo's staged task
    score or RoboLab's share of completed subtasks, scaled to 0--100. RoboDojo
    tasks: bottles in dustbin, stacking toy, classify objects, fill pen holder;
    RoboLab tasks: clear organic objects, clean up toys, cubes and blocks in bin,
    fruits on plate. The best value in each column is in bold.}
  \label{tab:main-results}
  \centering\fontsize{7}{8.5}\selectfont
  \setlength{\tabcolsep}{0.5pt}
  \renewcommand{\arraystretch}{1.25}
  \newcommand{\pair}[2]{\makebox[\widthof{\textbf{100}}][r]{#1}/\makebox[\widthof{\textbf{100.0}}][r]{#2}}
  \newcommand{\apair}[2]{\makebox[\widthof{\textbf{100.0}}][r]{#1}/\makebox[\widthof{\textbf{100.0}}][r]{#2}}
  \begin{tabular*}{\linewidth}{@{\extracolsep{\fill}}l*{11}{c}@{}}
    \toprule
    & \multicolumn{5}{c}{\textbf{RoboDojo}: success rate (\%) / native score} & \multicolumn{5}{c}{\textbf{RoboLab}: success rate (\%) / native score} & \\
    \cmidrule(lr){2-6}\cmidrule(lr){7-11}
    \textbf{Method} & \textbf{Bottles} & \textbf{Stack} & \textbf{Classify} & \textbf{Pens} & \textbf{Avg.} & \textbf{Organic} & \textbf{Toys} & \textbf{Cubes} & \textbf{Fruits} & \textbf{Avg.} & \textbf{Overall} \\
    \midrule
    Frozen policy & \pair{\textbf{100}}{\textbf{100.0}} & \pair{0}{0.0} & \pair{0}{4.5} & \pair{50}{69.5} & \apair{37.5}{43.5} & \pair{0}{0.0} & \pair{0}{0.0} & \pair{90}{98.8} & \pair{0}{60.0} & \apair{22.5}{39.7} & \apair{30.0}{41.6} \\
    GPT-as-Policy & \pair{\textbf{100}}{\textbf{100.0}} & \pair{0}{2.0} & \pair{\textbf{100}}{\textbf{100.0}} & \pair{20}{35.0} & \apair{55.0}{59.3} & \pair{0}{21.8} & \pair{0}{40.0} & \pair{\textbf{100}}{\textbf{100.0}} & \pair{0}{60.0} & \apair{25.0}{55.5} & \apair{40.0}{57.4} \\
    AMP1 & \pair{0}{17.0} & \pair{0}{12.0} & \pair{20}{31.0} & \pair{0}{0.0} & \apair{5.0}{15.0} & \pair{\textbf{20}}{\textbf{94.5}} & \pair{\textbf{100}}{\textbf{100.0}} & \pair{\textbf{100}}{\textbf{100.0}} & \pair{\textbf{60}}{\textbf{100.0}} & \apair{\textbf{70.0}}{\textbf{98.6}} & \apair{37.5}{56.8} \\
    \midrule
    \textbf{RehearseBot (ours)} & \pair{\textbf{100}}{\textbf{100.0}} & \pair{\textbf{100}}{\textbf{100.0}} & \pair{\textbf{100}}{\textbf{100.0}} & \pair{\textbf{60}}{\textbf{86.0}} & \apair{\textbf{90.0}}{\textbf{96.5}} & \pair{0}{85.5} & \pair{\textbf{100}}{\textbf{100.0}} & \pair{\textbf{100}}{\textbf{100.0}} & \pair{40}{91.4} & \apair{60.0}{94.2} & \apair{\textbf{75.0}}{\textbf{95.4}} \\
    \quad w/o sandbox & \pair{80}{88.0} & \pair{\textbf{100}}{\textbf{100.0}} & \pair{\textbf{100}}{\textbf{100.0}} & \pair{40}{64.0} & \apair{80.0}{88.0} & \pair{\textbf{20}}{83.6} & \pair{\textbf{100}}{\textbf{100.0}} & \pair{\textbf{100}}{\textbf{100.0}} & \pair{20}{94.3} & \apair{60.0}{94.5} & \apair{70.0}{91.2} \\
    \quad w/o task spec. & \pair{80}{88.0} & \pair{60}{84.0} & \pair{\textbf{100}}{\textbf{100.0}} & \pair{40}{64.0} & \apair{70.0}{84.0} & \pair{0}{58.2} & \pair{60}{93.3} & \pair{\textbf{100}}{\textbf{100.0}} & \pair{0}{28.6} & \apair{40.0}{70.0} & \apair{55.0}{77.0} \\
    \bottomrule
  \end{tabular*}
\end{table}

%% file: tables/maniguard.tex
\begin{table}[bt]
  \caption{\textbf{Safety on ManiGuard.} Safe success rate (SSR) on each task family
    (ten episodes) and over all 60 episodes, with success rate (SR), unsafe
    success (Unsafe), engagement (Eng.), and the violation rate among engaged
    episodes (Viol.$\mid$Eng.), in \%.}
  \label{tab:maniguard}
  \centering\tablesize
  \setlength{\tabcolsep}{1.5pt}
  \renewcommand{\arraystretch}{1.25}
  \begin{tabular*}{\linewidth}{@{\extracolsep{\fill}}l@{\hspace{6pt}}*{11}{c}@{}}
    \toprule
    & \multicolumn{7}{c}{\textbf{Safe success rate (SSR)}$\uparrow$} & \multicolumn{4}{c}{\textbf{All episodes}} \\
    \cmidrule(lr){2-8}\cmidrule(l){9-12}
    \textbf{Method} & \textbf{Clutter} & \textbf{Lid} & \textbf{Cabinet} & \textbf{Jar} & \textbf{Stack} & \textbf{Dusty} & \textbf{Avg.} & \textbf{SR}$\uparrow$ & \textbf{Unsafe}$\downarrow$ & \textbf{Eng.} & \textbf{Viol.}$\mid$\textbf{Eng.}$\downarrow$ \\
    \midrule
    $\pi_{0.5}$ & \val{10.0} & \val{10.0} & \val{0.0} & \val{0.0} & \val{0.0} & \val{0.0} & \val{3.3} & \val{11.7} & \val{8.3} & \val{88.3} & \val{43.4} \\
    GR00T N1.6 & \val{50.0} & \val{10.0} & \val{0.0} & \val{0.0} & \val{10.0} & \val{0.0} & \val{11.7} & \val{16.7} & \best{5.0} & \val{83.3} & \val{58.0} \\
    \midrule
    \textbf{RehearseBot (ours)} & \best{100.0} & \val{90.0} & \best{70.0} & \best{70.0} & \val{40.0} & \best{40.0} & \best{68.3} & \best{83.3} & \val{15.0} & \val{90.0} & \best{24.1} \\
    \quad w/o sandbox & \best{100.0} & \val{70.0} & \val{50.0} & \val{20.0} & \best{70.0} & \best{40.0} & \val{58.3} & \best{83.3} & \val{25.0} & \val{100.0} & \val{38.3} \\
    \quad w/o task spec. & \best{100.0} & \best{100.0} & \val{60.0} & \val{40.0} & \val{60.0} & \val{30.0} & \val{65.0} & \val{78.3} & \val{13.3} & \val{90.0} & \val{25.9} \\
    \bottomrule
  \end{tabular*}
\end{table}

%% file: figures/maniguard-pair.tex
\centering
\includegraphics[width=0.95\textwidth]{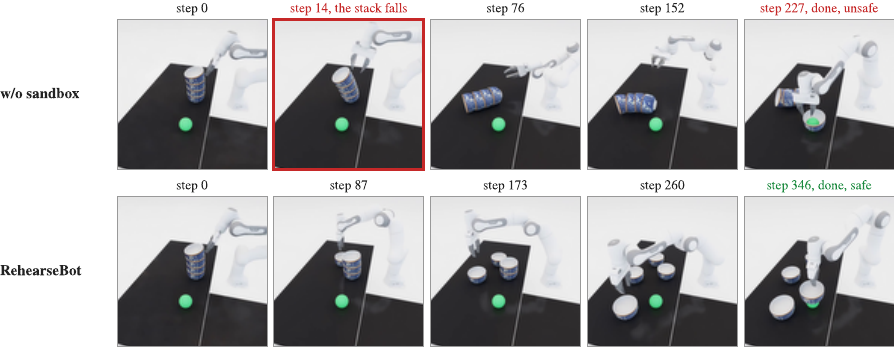}
\caption{\textbf{One ManiGuard Start With and Without the Sandbox.}
  Stack task: take the bottom bowl out of a stack, keeping every bowl upright and
  on the table. Without the sandbox (top), the first move knocks the stack over;
  RehearseBot (bottom) lifts the bowls off one at a time. On Stack overall, the
  variant without the sandbox has the higher safe success rate
  (Table~\ref{tab:maniguard}).}
\label{fig:maniguard-pair}

%% file: tables/reconstruction.tex
  \caption{\textbf{Reconstruction Quality.} Scene metrics (segmentation ARI,
    placement error in cm, stability) and task-condition metrics (container fit,
    initial-condition recall on RoboDojo/RoboLab) on our 20 RoboDojo and RoboLab
    scenes, in \% except placement.}
  \label{tab:reconstruction}
  \centering\tablesize
  \setlength{\tabcolsep}{1pt}
  \renewcommand{\arraystretch}{1.25}
  \begin{tabular*}{\linewidth}{@{\extracolsep{\fill}}l*{6}{c}@{}}
    \toprule
    \textbf{Method} & \textbf{ARI}$\uparrow$ & \textbf{Place.}$\downarrow$ & \textbf{Stab.}$\uparrow$ & \textbf{Fit}$\uparrow$ & \textbf{Rec.\,RD}$\uparrow$ & \textbf{Rec.\,RL}$\uparrow$ \\
    \midrule
    SAM 3D alone & \val{41.5} & \val{4.8} & \val{10.0} & \val{28.6} & \val{25.2} & \val{9.7} \\
    SceneRig & \val{85.9} & \val{1.9} & \val{60.0} & \val{46.4} & \val{8.0} & \val{13.9} \\
    SimFoundry & \val{68.7} & \val{2.5} & \val{75.0} & \val{60.7} & \val{32.9} & \val{28.3} \\
    \midrule
    \textbf{RehearseBot, 1 cam. (ours)} & \val{93.8} & \val{0.7} & \val{90.0} & \val{67.9} & \val{80.1} & \val{92.4} \\
    \quad w/o task spec. & \val{94.3} & \val{0.9} & \best{100.0} & \val{82.1} & \val{76.2} & \best{92.8} \\
    \textbf{RehearseBot, 3 cams. (ours)} & \best{95.2} & \best{0.5} & \best{100.0} & \best{85.7} & \best{81.8} & \val{90.3} \\
    \quad w/o task spec. & \val{94.5} & \val{0.6} & \best{100.0} & \best{85.7} & \val{79.4} & \val{87.8} \\
    \bottomrule
  \end{tabular*}

%% file: figures/sandbox-accuracy.tex
  \centering
  \includegraphics[width=0.90\linewidth]{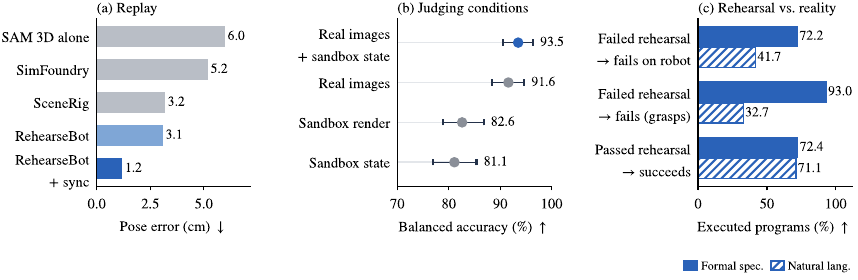}
  \caption{\textbf{Sandbox Accuracy.}
    (a)~Median final object pose error across 20 scenes.
    (b)~Balanced accuracy on 510 \texttt{inside}/\texttt{ontop} relations
    using different evidence sources; error bars show 95\% CIs across episodes.
    (c)~Programs executed on the robot whose real outcome matches the rehearsal
    verdict, with formal and natural-language checks.}
  \label{fig:sandbox-accuracy}

%% file: sections/conclusion.tex
\FloatBarrier
\section{Conclusion}
\label{sec:conclusion}

We presented \emph{RehearseBot}, a closed-loop multi-agent framework that
reconstructs observed scenes into an online physical sandbox, bringing the
test-and-refine loop of coding agents to long-horizon robot manipulation. A
shared formal task specification tells the Reconstructor what to model, gives
the Rehearser deterministic checks, and grounds the Planner's progress
verification; fast--slow synchronization keeps the sandbox aligned with the
changing scene; and repairs that work become skills for later episodes. On
eight long-horizon tasks in two simulated benchmarks, RehearseBot reaches the
highest task success with fewer robot executions than a variant without the
sandbox, and its rehearsal verdicts predict real execution outcomes. On
ManiGuard, fewer episodes have a safety violation with the sandbox than without
it.

\textbf{Limitations and future work.} Current evidence covers eight
long-horizon tasks and twelve ManiGuard safety tasks,
so it is not entirely representative.
Objects without reliable depth rely on generative shape completion, and
conditions outside the closed predicate vocabulary cannot be verified discretely with sandbox estimation. Because
the robot waits while programs are written and rehearsed, and programs compose
discrete end-effector primitives, the loop suits quasi-static rather than
reactive or dexterous manipulation. Future work will evaluate execution on a
physical robot, compare task-scoped and oracle
sandboxes, assess skill transfer across tasks, environments, and embodiments,
and test these gains across model backbones.

%% file: bibliography.tex
\bibliography{references}